\documentclass[journal]{IEEEtai}
\usepackage[colorlinks,urlcolor=blue,linkcolor=blue,citecolor=blue]{hyperref}
\usepackage{color,array}
\usepackage{graphicx}
\usepackage{listings}
\usepackage{cite}
\usepackage{amsmath}
\usepackage{amssymb}
\usepackage{algorithm}
\usepackage{algpseudocode}
\usepackage{multirow}
\begin{document}
\title{RadXAI: Evidence-Grounded and Verifiable Reasoning for Medical VLMs Using Radiology Data} 

\author{Shahira K C, \IEEEmembership{(Member, IEEE)},    Abhimanyu Prajapati, Sai Jagarlamudi, Sagar Bisht,  Koleti Yashwanth Chowdary and C Krishna Mohan, \IEEEmembership{(Senior Member, IEEE)}
\thanks{This work has been submitted to the IEEE for possible publication. Copyright may be transferred without notice, after which this version may no longer be accessible.}
\thanks{Shahira K C, Abhimanyu Prajapati, Sai Jagarlamudi, Koleti Yashwanth Chowdary, and C. Krishna Mohan are with the Indian Institute of Technology Hyderabad, Hyderabad 502284, India (\mbox{e-mail}: shahira.kc@prjt.cse.iith.ac.in; cs25mtech14022@iith.ac.in; ai25mtech14002@iith.ac.in; co23btech11009@iith.ac.in; ckm@cse.iith.ac.in).}
\thanks{Sagar Bisht is with the Indian Institute of Science Education and Research (IISER) Berhampur, Berhampur, India (e-mail: sagarb23@iiserbpr.ac.in).}}
\maketitle

\begin{abstract}

Vision Language Models (VLMs) have extensive clinical applications resulting in an increasing demand for medical vision language models (Medical VLMs). Despite the promising results of VLMs, they are susceptible to hallucinations that are clinically dangerous and also poorly captured by text generation metrics. Retrieval augmented generation (RAG) helps in reducing hallucinations by incorporating relevant external knowledge during the autoregressive generation process. In this work, we use Visual RAG (VRAG) on the CheXpert Plus corpus with LLaVA 1.5-7B as the backbone, and measure hallucination directly through a controlled probing protocol. This framework takes an X-ray image as input to perform visual question answering (VQA) and medical report generation alongside mitigating hallucinations in the VLMs. LLaVA is first finetuned on frontal chest X-ray images paired with their raw reports, and then trained for VRAG. VQA test pairs are automatically constructed from the radiology reports, and three models are evaluated: a base model, a domain adapted model, and a VRAG finetuned model. All are evaluated under three retrieval conditions: no retrieval, VRAG retrieval, and a random-retrieval control. On CheXpert Plus, V-RAG finetuning with retrieval raises finding level precision from 0.549 to 0.844 and MCC from +0.159 to +0.472,
corresponding to a reduction in the hallucination rate from $45.1\%$ to $15.6\%$; the
ordering \emph{no-retrieval} $<$ \emph{random} $<$ \emph{VRAG} holds for both trained
models on CheXpert Plus, MIMIC-CXR and IU X-Ray datasets. We found that retrieval relevance with visual grounding drives hallucination reduction. The generated reports are further grounded visually using MAIRA-2. This localizes image regions corresponding to individual findings, enabling human evaluators to interactively verify the generated reports through an interactive application we developed.
To reduce the bias, we further do reasoning chains using Reinforcement Learning with Verifiable Reward (RLVR), enabling the model to do better reasoning to provide reliable and fair answers.

\end{abstract}

\begin{IEEEImpStatement}
Recent research in VLMs focuses on healthcare applications for interpreting diagnostic images and reports and hence reduce workload of radiologists and  support faster diagnosis. However, they can sometimes report findings that are not part of the image input. Such errors are particularly concerning in clinical applications and are not always reflected in conventional text-generation metrics. In our experiments, the baseline model hallucinated $45.1\%$ of its reported findings. To address this limitation, we introduce a visual grounding with retrieval augmented generation framework that grounds the model's responses in similar X-ray images and their corresponding reports. This approach reduced the hallucination rate to $ 15.6 \% $ and improved finding-level precision from 0.549 to 0.844 on CheXpert Plus. We observed similar improvements on MIMIC-CXR and IU X-Ray datasets also. This research further incorporates reinforcement learning with verifiable rewards to encourage more reliable and evidence-based reasoning. Clinical validation was done by developing an app and sharing it with volunteer medical practitioners.  In future, this approach could serve as a second reader for radiologists, support chest X-ray triage in understaffed hospitals, and improve access to radiology expertise in rural and resource-constrained settings.

\end{IEEEImpStatement}


\section{Introduction}
Artificial Intelligence (AI) systems, especially Large Language Models (LLMs) \cite{singhal2023large}, have facilitated diverse healthcare applications such as diagnostic reasoning, medical recommendation, and report generation \cite{Hartsock2024}. LLMs primarily focus on autoregressive text generation in response to textual queries. However, the image modality plays a crucial role in disease detection. Thus, Vision Language Models (VLMs), which integrate visual and linguistic capabilities, are increasingly being explored for medical image analysis, enabling tasks such as image interpretation, disease detection, abnormality localization, and automated radiology report generation. This has resulted in advancing research on Medical-VLMs (Med-VLMs) \cite{zhao2025medrag}, \cite{Hartsock2024} models that are pre-trained on medical image and text understanding, such as BiomedCLIP \cite{zhang2023biomedclip}, MedGemma \cite{sellergren2025medgemma}, and Med-Flamingo \cite{moor2023medflamingo}. These are trained on generalist medical data drawn from scientific articles in National Institutes of Health (NIH), PubMed Central (PMC), as well as clinical imaging archives and medical textbook corpora, rather than on task-specific clinical datasets. 

However, LLMs trained on generalized corpora often struggle with medical tasks that demand specialized domain knowledge\cite{singhal2023large}. This limitation stems from the difficulty in capturing subtle clinical nuances. As a result, LLMs often do not reason effectively in complex domain-specific scenarios, and precise reasoning requires understanding semantically similar, yet clinically distinct entities.

\begin{figure*}
    \centering
    \includegraphics[width=\linewidth, height=5.4cm]{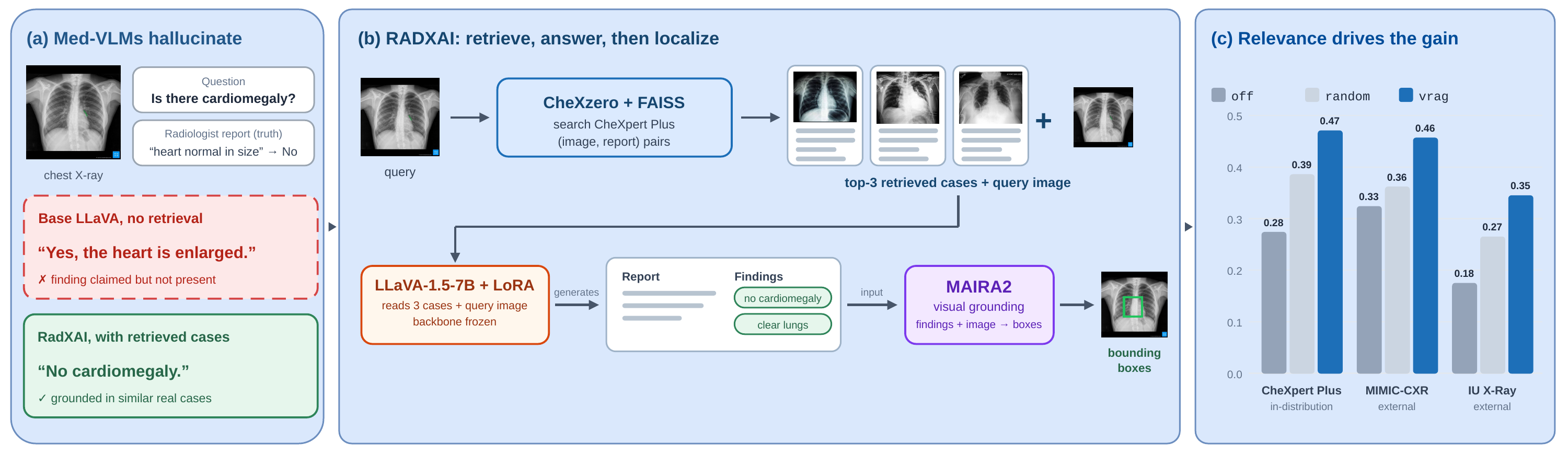}
    \caption{An illustration of \textit{(a)} hallucination of VLM's in radiology and it's reduction through RADXAI. Without visual grounding, the baseline generates findings that are not supported by the input image. \textit{(b,c)} RADXAI retrieves clinically relevant reference cases and grounds the generated findings in corresponding image regions, thereby producing a radiology report that is more consistent with the visual evidence.}
    \label{figure1}
\end{figure*}

Over time, researchers have focused on improving the reliability of Med-VLMs using various techniques including fine tuning and Retrieval Augmented Generation (RAGs) \cite{lewis2020retrieval}. Fine-tuning adapts a foundation model to a specific downstream task, but fine-tuned models are prone to confident hallucinations in domain-specific applications such as healthcare. RAG-based methods, by contrast, are used for fetching the information from external databases and augment it with the responses generated by the LLMs. Despite it helps to give external references during the inference stage to give answers based on context, still it have some limitations in itself. These models are prone to hallucinations, which are critical in healthcare with answers not grounded based on the visual inputs. In Mirage \cite{asadi2026mirage}, the authors came to an striking finding that VLMs produce confident responses even when the input image is entirely absent. In critical medical scenarios, such unsupported and fabricated outputs can result in potentially fatal decisions. Motivated by these challenges, our main contributions are as follows:

\begin{itemize}
    \item We developed a framework \textbf{RADXAI}, for grounding Med-VLM outputs with retrieved visual evidence, and measure hallucinations through controlled entity probing rather than text-similarity scores alone.
    
    \item Developed \textbf{test\_vqa}, a hallucination benchmark across three datasets: CheXpert Plus~\cite{chambon2024chexpert}, MIMIC-CXR~\cite{johnson2019mimic}, and Indiana University chest X-ray (IU X-Ray)~\cite{demner2016iu}. It is POPE-style~\cite{li2023pope} hallucination benchmark of automatically constructed, per-image-balanced, semantically sibling safe \textit{Yes/No} questions. It is evaluated with Matthews Correlation Coefficient (MCC) and standard classification metrics under the three different retrieval conditions.

\item External benchmarking of the same protocol is done on MIMIC-CXR and IU X-Ray, showing the effect is not confined to the training distribution.

\item  We also conducted a systematic evaluation across subsets of the CheXpert, MIMIC-CXR, and  IU X-Ray datasets, using F1, Precision, Recall, and Matthews Correlation Coefficient (MCC) to assess both generalization quality and reliability of the framework. 

\item RLVR approach is used \emph{when} to retrieve via GRPO with verifiable reward, to learn whether the retrieval is worth invoking. 

\item In addition to the binary VQA evaluation, the findings in the VRAG-generated reports were spatially grounded using MAIRA-2~\cite{bannur2024maira} and compared against the ground truth. 

We further validated the framework, by developing an app and sharing through expert evaluation by medical practitioners,  who assessed 100 generated outputs for the presence of hallucinated findings and the extent of evidence grounding.

\end{itemize}

\section{Literature Review} 
\subsection {VLMs for Clinical Intelligence}  The remarkable predictive performance of LLMs has given rise to a new class of medical LLMs that are capable of jointly reasoning over clinical images and text. BiomedCLIP \cite{zhang2023biomedclip} employs contrastive image-text pretraining similar to CLIP \cite{radford2021learning}. It is trained on PMC-15M image-text dataset from scientific papers collected from PubMed Central (PMC). Med-Flamingo \cite{moor2023medflamingo} extended OpenFlamingo through continued pretraining on medical publications and textbooks, targeting few-shot visual question answering over interleaved image-text sequences. Recently, MedGemma \cite{sellergren2025medgemma} by Google combined a Gemma-3 based backbone with a domain tuned vision encoder (MedSigLIP), trained across radiology, dermatology, and pathology images. However, these models are trained on literature corpora rather than fine-tuned for narrow clinical tasks, and hence may fail to distinguish semantically overlapping clinical entities.

\subsection{RAG for Medical LLMs} 

The pre-trained LLMs achieves SOTA results on fine tuned downstreamed tasks, however still is challenging in specific knowledge intensive tasks like healthcare applications. Retrieval Augmented Generation (RAG)~\cite{lewis2020retrieval} enhances the answers generated by LLMs by incorporating information fetched from an external database or knowledge bases that contains medical documents, reports or electronic health records (EHR) \cite{li2026rad, chen2025towards, li2025biomedrag, zhao2025medrag}. RAG retrieves the top-$k$ documents from the knowledge base based on the similarity between  the query embeddings and the document embeddings. However, they may struggle to adapt to complex and evolving medical cases.  In the work, \cite{abo2025survey} the authors lists the potential challenges, for instance domain-specific nuances in Med-LLMs as medical corpora contains specialized terminologies, or contextual dependencies that general-purpose LLMs may misinterpret. 

\subsection{Reinforcement Learning from Human and AI Feedback}
In recent years, the reasoning capabilities of LLMs have improved significantly. This enhanced reasoning ability strengthens Retrieval-Augmented Generation (RAG), particularly for queries that require multi-step retrieval and complex reasoning. Reinforcement learning (RL) has emerged as an effective approach for steering model behavior toward more reliable and faithful outputs beyond architectural or RAG-based methods \cite{chen2026learning}. RL optimizes model behavior by assigning rewards to desirable responses, thereby improving reasoning and decision-making. Reinforcement Learning from Human Feedback (RLHF)~\cite{ouyang2022training} trains a reward model using human preference judgments and subsequently optimizes the policy against this learned reward signal. Reinforcement Learning from AI Feedback (RLAIF) \cite{lee2024rlaif} was proposed as a scalable alternative, replacing human preference annotations with preferences generated by an LLM acting as a judge. RLAIF has demonstrated performance comparable to RLHF on tasks such as summarization and dialogue generation while substantially reducing the cost of human annotation. More recently, Reinforcement Learning with Verifiable Rewards (RLVR) has gained attention as an alternative paradigm that replaces subjective preference-based rewards with objective, automatically verifiable reward signals. Instead of relying on human or AI preference models, RLVR rewards responses based on whether they satisfy predefined correctness criteria or verifiable outcomes, making it particularly suitable for domains where ground-truth answers or verification mechanisms are available. This objective reward formulation encourages models to produce more accurate and logically consistent reasoning while avoiding biases inherent in preference-based supervision. In medical question answering, AI-generated and verifiable reward signals may therefore reduce human-feedback bias while guiding models toward more reliable and clinically faithful outputs.

\section{Methodology}

\begin{figure*}
    \centering
    \includegraphics[width=\linewidth, height=6.5cm]{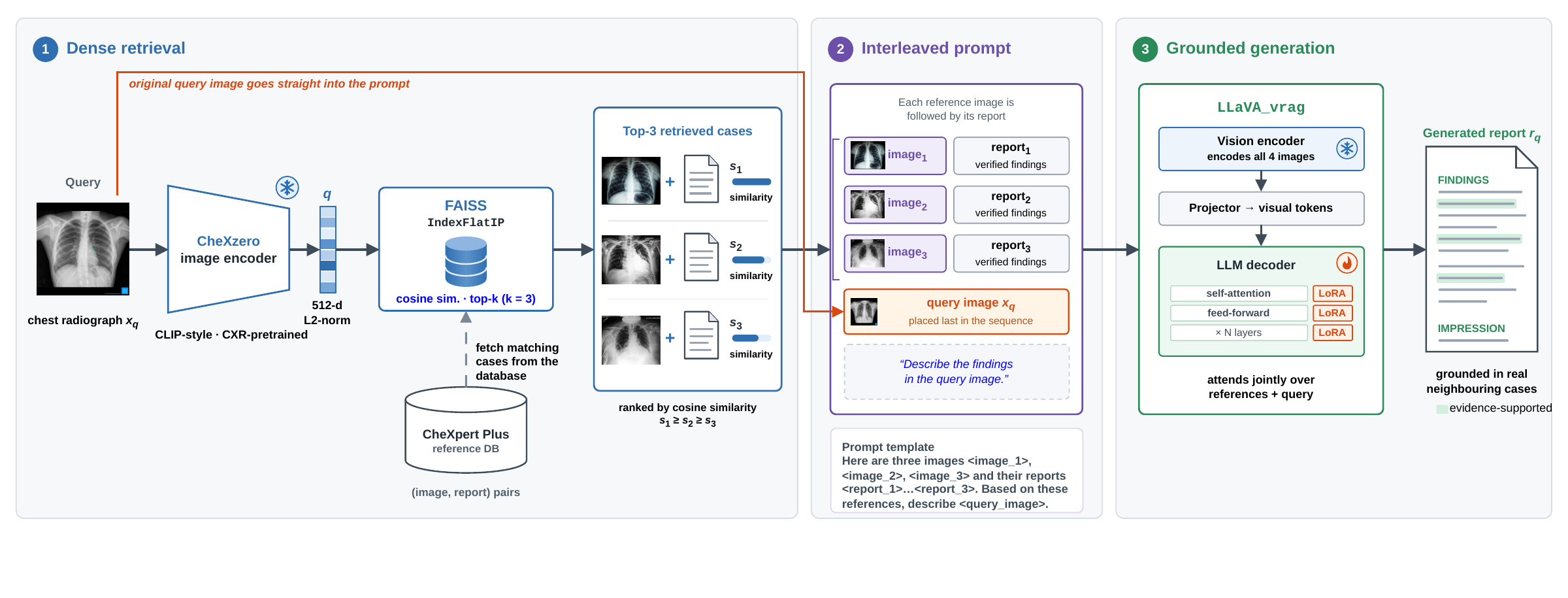}
    \caption{The overall architecture for the V-RAG inference pipeline. 
    The query radiograph is encoded with CheXzero into a 512-d vector and matched against a FAISS index built from the CheXpert Plus
reference database; the top-3 image report cases are placed in an interleaved
multi-modal prompt (each reference image followed by its verified report, with the
query image placed last) and fed to \texttt{llava\_vrag}, which generates a report
grounded in real neighbouring cases.}
    \label{figure2}
\end{figure*}

\begin{figure}
    \centering
    \includegraphics[width=0.85\linewidth, height=3cm]{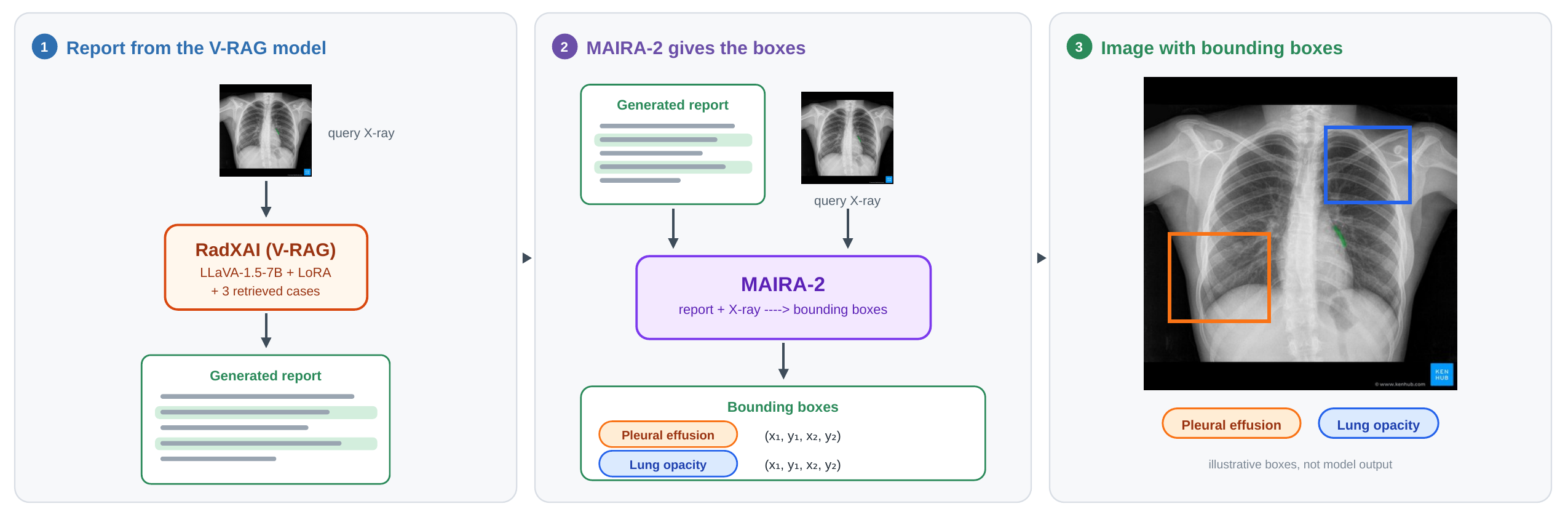}
    \caption{To assess visual grounding, the report generated by VRAG is processed using MAIRA-2 to localize the corresponding findings through bounding-box predictions.}
    \label{figure3}
\end{figure}

In this work, we construct a clinically grounded Visual Question Answering (VQA) dataset for chest X-rays from CheXpert Plus \cite{chambon2024chexpert} to enable question answering and to produce a report $r_q$ for a given query radiograph $x_q$. This dataset is used for evaluating the amount of hallucination. 
 As a first step, we build an end-to-end pipeline that uses Qwen2.5-14B-Instruct~\cite{qwen2024} to convert raw chest X-ray reports into structured disease entities and binary Visual Question Answering (VQA) pairs. The pipeline first extracts clinical entities from the raw radiology reports and then deterministically constructs VQA pairs from the extracted entities. We then finetune LLaVA-1.5-7B~\cite{liu2024improved} with LoRA~\cite{hu2022lora} on the resulting dataset for medical VQA. Following V-RAG~\cite{chu2025reducing}, the model also receives similar images and their reports retrieved from the training set. We compare three settings: no retrieval, V-RAG retrieval, and random retrieval. The random setting shows whether any gain comes from relevant images or simply from extra context. We also train a policy with Group Relative Policy Optimization (GRPO) and verifiable rewards that learns, for each question, whether retrieval is worth using. We use MAIRA-2~\cite{bannur2024maira} to locate the findings on the image, so that we can check whether an answer is supported by a visible region. An overview of the approach is as illustrated in Figure \ref{figure2} and Figure \ref{figure3}.

\section{Experiments}

The base LLAVA results in hallucinations, which is attributed to the fact that it lacks medical grounding. This is because it was never trained on curated radiological data with clinical supervision. To address this, we use Visual Retrieval Augmented Generation (V-RAG)~\cite{chu2025reducing}, which supplies retrieved images and their reports as context. Here, we reproduce and extend V-RAG on the CheXpert Plus corpus with LLaVA 1.5-7B as the backbone and study hallucination directly through a controlled entity probing protocol rather than through text scoring alone. We adopt a three-stage model progression that incorporates: (i)a base model (\textit{llava}), \textit{(ii)} domain adapted model obtained by supervised finetuning on CheXpert reports (\textit{llava\_domain}), and \textit{(iii) } a V-RAG model obtained by further finetuning of \textit{llava\_domain} on a mixture of retrieval-oriented
multi-image tasks (\textit{llava\_vrag}). All these are evaluated under three retrieval conditions: no retrieval, V-RAG retrieval, and a random control retrieval. The random control is essential, as it separates the benefit of clinically relevant evidence from the benefit of merely supplying additional context. We evaluate all models with MCC, accuracy, precision, recall, and F1 on CheXpert Plus, and test generalization on MIMIC-CXR and IU X-Ray. Finally, medical experts review 100 model outputs to confirm that our scores agree with expert judgment.

\subsection {Data Preprocessing and Preparation}
As the first step, we build a reproducible dataset preparation pipeline whose input is the raw radiology reports written by radiologists, and the output is a structured set of positive and negative VQA samples. The loaded raw reports are filtered for the frontal images only, and entities are extracted and normalized. Entity extraction is done using Qwen2.5-14B (Instruct, 4-bit quantized)~\cite{qwen2024} with a 16,384-token context window, retaining only reports with at least two positive entities.

The CheXpert Plus dataset comprises 223,462 unique pairs of radiology reports and chest radiographs in 187,711 studies of 64,725 patients. The image is used instead of the DICOM and that contributes to the image-text pair. We formulated a structured metadata and stable identifiers for each image-report pair. The raw radiology reports are read into a table, and the table column is used as the source for entity extraction.

The records are filtered by keeping valid CheXpert training image paths, by removing the empty raw reports, and removal of duplicates and unusable entries. The objective is to create a high-quality candidate pool where each record has enough clinical text for disease entity extraction for appropriate Named Entity Recognition (NER) and VQA pipeline. The filtered data frame is converted into a list of clean record dictionaries and these records form a direct input to the Qwen-based entity extraction stage. Qwen2.5-14B-Instruct (4-bit) is used as the clinical entity extractor, operating over a fixed canonical vocabulary of disease terms. 

\textit{Clinical Entity Extraction and Normalization: }
We use the pre-trained Qwen2.5/14B/Instruct model as a clinical entity extractor. The model is prompted to extract entities under a strict positive-only assertion rule to prevent cross-report information leakage in the model's output. To ensure the extracted corpus is clinically informative, we retain only reports yielding more than a minimum threshold of positive entities ($>=2$), targeting a curated set of positive rich image report pairs. A controlled sanity  checks are done to validate extraction behavior (true positives, correctly ignored negations, and handling of clinically supported uncertainty) prior to full-scale extraction.

Raw extracted entities are normalized to merge lexical variants of the same clinical concept. For instance, tumor, tumour, carcinoma is merged into a single canonical label, for a consistent final vocabulary. This normalization is performed to prevent VQA generation from rerunning  and reinterpreting the entity labels.

\subsection{Deterministic VQA Pair Generation}
Given the finalized, normalized entity set per report, we construct binary VQA pairs using pure set-logic, with no LLM involvement at this stage:

Positive pairs: for every entity in the entity list, we generate a question of the form \textit{``Is there $\langle$entity$\rangle$ in this X-ray?''} with answer \textit{Yes}. Negative pairs: for an equal number of findings absent from the report, we ask the same question with answer \textit{No}. Fig.~\ref{fig:construct} illustrates the VQA pair generation.

To prevent semantically ambiguous negatives, semantic-sibling exclusion mechanism is done: entities that are clinically near-synonymous with a present finding \textit{(e.g., pleural effusion and loculated effusion; cardiomegaly and cardiac enlargement)} are excluded from the negative candidate pool for that image. Rather than penalizing minor differences in clinically equivalent terminology, this approach focuses on the underlying clinical content, resulting in a fairer and less ambiguous benchmark.

Each generated pair is assigned a stable identifier linking it back to its source image and patient. The full positive/negative pool is shuffled before being split and saved. A final validation pass confirms field completeness, ID uniqueness, per-image Yes/No balance, and that no LLM-derived free-text answers leaked into the final dataset.

\subsection{Domain Adaptation ({llava\_domain})} 
Starting from LLaVA 1.5-7B, we perform supervised finetuning (SFT) on approximately $100{,}000$ (image, report) pairs from CheXpert Plus exposing the model to the radiological language. 
Finetuning uses Low-Rank Adaptation (LoRA) for one epoch at learning rate $5\!\times\!10^{-5}$
with a cosine schedule and $0.03$ warmup, updating only the injected low-rank adapters while the backbone stays frozen, on an NVIDIA A100-SXM4-40GB. The resulting model, \texttt{llava\_domain}, understands single chest radiographs (remains single image) and cannot yet exploit reference cases. The evaluation is performed on a held-out split on the curated VQA dataset as shown in Table 2 to 4 in the ablation studies.

\subsection{Inference using VRAG} 
Retrieval is performed in an image embedding space. Each database image is encoded with CheXzero \cite{tiu2022expert}, a CLIP-style model contrastively pretrained on
chest radiographs, yielding a $512$-dimensional $L_2$-normalised vector. Vectors are indexed with FAISS \cite{johnson2019billion} using an inner-product index, so that inner product equals cosine similarity on normalised vectors. At query time the query image is encoded with the same encoder and the $k\!=\!3$ nearest neighbours are retrieved; a self-leakage guard removes any neighbour that shares the query's patient identifier or image key, so a case is never retrieved as its own reference.

We select CheXzero through an encoder comparison that measures \emph{report-level}
retrieval quality: for each query we retrieve by image similarity and then measure the
cosine similarity between the query's report and the retrieved neighbour's report,
where higher indicates a clinically more similar case. Relative to a random floor and
an oracle that retrieves the most report-similar neighbour, CheXzero recovers more of
the available headroom than the alternative encoder we test, BiomedCLIP~\cite{zhang2023biomedclip},
yet even the best encoder closes only $\approx\!8\%$ of the gap to the oracle,
identifying retrieval quality as a standalone bottleneck and a direction for future work.

\subsection{VRAG Finetuning (\texttt{llava\_vrag})}
We finetune \texttt{llava\_domain} on a mixture of 33k retrieval-oriented multi-image tasks~\cite{chu2025reducing} with LoRA for one epoch (same
optimiser settings), updating only the adapters and distributing training across two
GPUs. The resulting \texttt{llava\_vrag} can attend across several images and their
reports, closing the multi-image gap. At inference the full system encodes the query
with CheXzero, retrieves the top-3 cases, and feeds their images and reports with the
query image (placed last) to \texttt{llava\_vrag}.

\subsection{The \texttt{test\_vqa} Hallucination Benchmark Construction}
\begin{figure}[t]
\centering
\includegraphics[width=\linewidth, height=4cm]{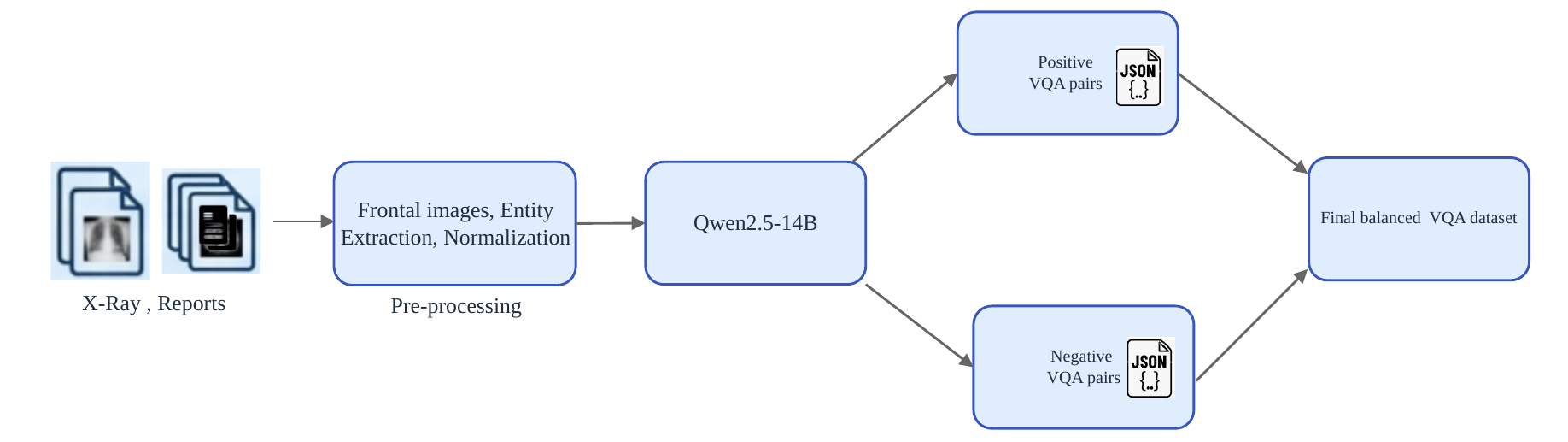}
\caption{Automatic construction of the \texttt{test\_vqa} probing benchmark (
CheXpert Plus; MIMIC-CXR and IU X-Ray follow the identical pipeline). Reports are
loaded and filtered to frontal, non-empty, one-per-patient cases; an LLM extracts and
normalises positive findings; positive and semantic-sibling-excluded negative Yes/No
pairs are generated and balanced.}
\label{fig:construct}
\end{figure}

Because scoring free-text hallucination directly is unreliable, we probe specific
findings with a balanced binary protocol in the POPE style \cite{li2023pope}. Each
item pairs an image with a candidate finding (e.g.\ ``consolidation'') and asks whether
the patient has it, with ground truth taken from the report. The construction pipeline
(Figure~\ref{fig:construct}) is fully automatic: positive findings are extracted from 
each report by a large language model (Qwen2.5-14B \cite{qwen2024}) performing
constrained clinical named-entity recognition against a fixed canonical finding list,
with explicit assertion and negation handling so negated and history-only findings are
not extracted; a second model pass normalises the raw entities to the canonical
vocabulary. For each retained image, positive questions are generated from its present
findings, and an equal number of negative questions are sampled from findings absent
in the report, \emph{excluding semantic siblings} of present findings so a negative is
never a paraphrase of a finding the patient actually has. This yields a
per-image-balanced, sibling-safe probing set. We identically construct three
benchmarks: CheXpert Plus (6{,}940 questions / 1{,}000 images), MIMIC-CXR (7{,}088 / 1{,}000, of which 7{,}056 have publicly available images)

\subsection{Grounding}
For each query we retrieve by image similarity and then measure the cosine similarity between the query’s report and the retrieved neighbour’s report, where higher indicates a clinically more similar case as given in Section IV-D. To assess visual grounding further, the report generated by VRAG is processed using MAIRA-2 ~\cite{bannur2024maira} to localize the corresponding findings through bounding box predictions as given by figure \ref{figure3}. The predicted regions are then examined to verify whether the reported abnormalities are supported by the visual evidence in the input radiograph, and results are given in figure \ref{websiteapp}.

\subsection{Metrics and Retrieval Conditions}
Under this protocol a false ``Yes'' is exactly a hallucination (a finding claimed but
not present) and a false ``No'' is a missed finding, so precision approximates one
minus the hallucination rate, and the Matthews Correlation Coefficient (MCC) provides a robust summary of agreement with the truth. We evaluate all three models under three retrieval conditions: (i)~\textbf{off}, query image only;
(ii)~\textbf{vrag}, the top-3 CheXzero/FAISS references; and (iii)~\textbf{random},
three references drawn at random from the database (additional context of no particular
relevance). Comparing \textbf{vrag} against \textbf{random} isolates the contribution of
retrieval relevance from that of extra context. For each of the nine configurations we
report Accuracy, Precision, Recall, F1 and MCC;  ROUGE is reported for completeness but, on single-word Yes/No answers.

\subsection{ Reinforcement Learning: When to Retrieve with GRPO} \label{sec:grpo}

The three stage model progression discussed in the methodology treats retrieval as an external switch like a configuration we set, not a choice the model makes. This is a limitation, because retrieval is not free. Encoding the query, searching the index and prepending three reference images inflates the visual token budget. Hence we ask whether the model can learn when retrieval is worth its cost, and optimize that decision with Group Relative Policy Optimization (GRPO) \cite{shao2024deepseekmath}. 

\textbf{Models:}
Both the policy and the reference are LLaVA-1.5-7B with the V-RAG
adapter. The backbone remains frozen throughout and only the LoRA parameters are updated, giving $47$M trainable parameters.

\textbf{Data:}
The corpus comprises $190{,}868$ chest radiographs from CheXpert
Plus, each paired with a parquet record carrying patient
identifier, study number and the full radiologist-written report. The retrieval index holds $63{,}509$ studies embedded with the CheXzero encoder 
and searched with FAISS returning the top $k{=}3$ neighbours for a given query.

We construct the RL dataset as follows. All patients appearing in the $1{,}000$-image \texttt{test\_vqa} evaluation set are removed from the $63{,}509$ retrieval rows, so no question the model trains on concerns a patient it will later be evaluated on. From the remainder we sample $8{,}000$ query images and draw four questions per image; two with ground-truth answer \texttt{yes} and two with \texttt{no}. This yields a
per-image balanced set of $32{,}000$ examples. Each example is stored as one JSONL record holding the query path, the queried entity, the ground-truth answer, and the identifiers of its three FAISS neighbours:

\begin{figure}[H]
\centering
\begin{lstlisting}[linewidth=\columnwidth, breakatwhitespace=false, breaklines=true, basicstyle=\ttfamily\scriptsize]
{
  "query_key": "patient00845/study1/view1_frontal.png",
  "entity": "Cardiomegaly",
  "gt": "yes",
  "cached_refs": [
    {"png_key": "patient10203/study2/view1_frontal.png",
     "report": "PORTABLE CHEST: mild cardiomegaly..."},
    {"png_key": "patient07188/study1/view1_frontal.png",
     "report": "AP CHEST: heart normal in size..."},
    {"png_key": "patient09033/study1/view1_frontal.png",
     "report": "PA CHEST: Stable cardiomegaly..."}
  ]
}
\end{lstlisting}
\label{fig:rl-example}
\end{figure}

\textbf{Rollout structure:}
The rollout consists of three stages. In \textit{Stage~1} the policy receives the query image and the question, together with an instruction to decide before answering  whether it needs to consult similar reference cases, and to reply with exactly one
of \texttt{RETRIEVE} or \texttt{ANSWER NOW}. We parse this response into a binary indicator

\begin{equation}
  z =
  \begin{cases}
    1, & \text{response begins with } \texttt{RETRIEVE}, \\
    0, & \text{otherwise.}
  \end{cases}
  \label{eq:decision}
\end{equation}

In \textit{Stage~2} the policy answers. If $z{=}1$, it is re-prompted with the query image, the three retrieved radiographs and their associated reports, and answers \textit{yes} or \textit{no}. If $z{=}0$, it answers from the query image and the
textual question alone. \textit{Stage~3} parses the answer and compares it against the ground truth, giving a correctness indicator $c \in \{0,1\}$.

Note that the fallback branch of Eq.~\ref{eq:decision} assigns $z{=}0$ to any malformed Stage-1 response. This makes \texttt{ANSWER NOW} the default under parsing failure.

\textbf{Reward:}
The reward couples answer correctness to an explicit retrieval penalty $\lambda \ge 0$. The reward computation is as follows:
\begin{equation}
  R = c - \lambda z 
    \label{eq:reward}
\end{equation}
The table~\ref{tab:reward} enumerates the four outcomes. It rewards a correct answer, charges a fixed toll for consulting the index,
and is indifferent between \texttt{yes} and \texttt{no} errors. Setting $\lambda{=}0$ recovers pure accuracy maximization and serves as our control.

\begin{table}[t]
\centering
\caption{Reward under Eq.~\ref{eq:reward} for the four combinations of answer
correctness $c$ and retrieval decision $z$.}
\label{tab:reward}
\small
\setlength{\tabcolsep}{6pt}
\begin{tabular}{|c|c|c|}
\hline
\textbf{Correct ($c$)} & \textbf{Retrieved ($z$)} & \textbf{Reward ($R$)} \\
\hline
$1$ & $0$ & $+1$ \\
$1$ & $1$ & $1 - \lambda$ \\
$0$ & $0$ & $0$ \\
$0$ & $1$ & $-\lambda$ \\
\hline
\end{tabular}
\end{table}

\paragraph{Group-relative advantage ($\hat{A}_g$):}
For each sampled question we draw $G{=}3$ independent rollouts
$\{o_1, o_2, o_3\}$ from the current policy and score each with Eq.~\ref{eq:reward},
giving $\mathbf{R} = [R_1, R_2, R_3]$. GRPO dispenses with a learned value network and instead normalizes within the group:
\begin{equation}
  \hat{A}_g \;=\; \frac{R_g - \operatorname{mean}(\mathbf{R})}
                        {\operatorname{std}(\mathbf{R}) + \epsilon},
  \qquad g = 1,\dots,G,
  \label{eq:advantage}
\end{equation}
with $\epsilon$ a small constant guarding the degenerate case in which all $G$
rollouts receive identical reward. That case is common here: the action space is small
enough that three rollouts frequently agree, in which case $\hat{A}_g{=}0$ for all $g$
and the step contributes no gradient.

\textbf{Objective:}
The sequence-level importance ratio is chosen as in \cite{zheng2025group} and is given by : 
$\varrho_g = \pi_\theta(o_g \mid x, q) / \pi_{\theta_{\text{old}}}(o_g \mid x, q)$.
The policy is updated by maximising 

\begin{equation}
\begin{split}
  \mathcal{J}(\theta) \;=\; \mathbb{E}\left[ \frac{1}{G}\sum_{g=1}^{G}
    \min\Bigl(\varrho_g \hat{A}_g,\;
    \operatorname{clip}(\varrho_g, 1{-}\varepsilon, 1{+}\varepsilon)\,\hat{A}_g\Bigr)
  \right] \\
  {}- \beta\, \mathbb{D}_{\mathrm{KL}}\!\left[\pi_\theta \,\|\, \pi_{\text{ref}}\right],
\end{split}
\label{eq:grpo}
\end{equation}

where $\varepsilon$ is the clipping threshold and $\beta$ controls drift from the
frozen reference. Only the LoRA parameters receive gradient, so the memory footprint
matches that of LoRA finetuning. The training loop is as given by Algorithm~\ref{alg:grpo}  We sample one question per step with replacement, perform $G{=}3$ rollouts, and update. Metrics are logged every $20$
steps and checkpoints written every $200$, for $3{,}000$ steps total. To trace the
accuracy--retrieval trade-off we launch five runs in parallel with
$\lambda \in \{0.00,\, 0.05,\, 0.10,\, 0.20,\, 0.30\}$, intending to recover a Pareto
frontier over answer accuracy and retrieval rate.

\begin{algorithm}[t]
\caption{GRPO training over the retrieval decision}
\label{alg:grpo}
\small
\begin{algorithmic}[1]
\Require RL dataset $\mathcal{D}$; policy $\pi_\theta$; frozen reference
         $\pi_{\text{ref}}$; penalty $\lambda$; group size $G{=}3$
\For{$t = 1$ \textbf{to} $3000$}
  \State Sample $(x, q, y) \sim \mathcal{D}$ with replacement
  \For{$g = 1$ \textbf{to} $G$}
    \State $z_g \gets \textproc{Decide}(\pi_\theta, x, q)$
           \Comment{Stage 1, Eq.~\ref{eq:decision}}
    \If{$z_g = 1$}
      \State $\mathcal{K} \gets \textproc{FaissTopK}(x, k{=}3)$
      \State $\hat{y}_g \gets \textproc{Answer}(\pi_\theta, x, q, \mathcal{K})$
    \Else
      \State $\hat{y}_g \gets \textproc{Answer}(\pi_\theta, x, q)$
    \EndIf
    \State $c_g \gets \mathbb{1}[\hat{y}_g = y]$ \Comment{Stage 3}
    \State $R_g \gets c_g - \lambda z_g$
  \EndFor
  \State $\hat{A}_g \gets (R_g - \operatorname{mean}(\mathbf{R}))/(\operatorname{std}(\mathbf{R}) + \epsilon)$
  \State $\theta \gets \theta + \eta \nabla_\theta \mathcal{J}(\theta)$
         \Comment{Eq.~\ref{eq:grpo}}
  \If{$t \bmod 20 = 0$} \State log metrics \EndIf
  \If{$t \bmod 200 = 0$} \State save checkpoint \EndIf
\EndFor
\end{algorithmic}
\end{algorithm}

\section{Results and Ablations}

\subsection{Setup} 
To validate the findings, all models are LoRA-adapted variants of LLaVA-1.5-7B loaded in 4-bit precision with the Unsloth runtime. Retrieval references are drawn from the fixed CheXpert Plus V-RAG database in all settings, so the external benchmarks measure cross-distribution \textit{query} generalization with a common reference corpus. Inference is data parallel across two NVIDIA T4 GPUs. For the external corpora we exclude cases whose image is unavailable in the corresponding public collection; the evaluated counts are $6{,}940$
(CheXpert), $7{,}056$ (MIMIC-CXR) and $3{,}076$ (IU X-Ray).

\subsection{Main Results}
The approach is evaluated
using F1, Precision, Recall, and Matthews Correlation
Coefficient (MCC) as evaluation metrics. 
Tables~\ref{tab:chexpert}, \ref{tab:mimic} and~\ref{tab:iu} report all nine configurations on the three benchmarks. All the findings are consistent across the corpora. 

\subsubsection{V-RAG retrieval yields the best model.} Across all three benchmarks, \texttt{llava\_vrag} with V-RAG retrieval is the top-performing configuration:
MCC $+0.472$ on CheXpert, $+0.458$ on MIMIC-CXR and $+0.346$ on IU X-Ray, with high precision
($0.844$, $0.850$, $0.837$ respectively) which implies few false-positive findings, the direct measure of hallucination.  

\paragraph{Relevance, not context, drives the gain.} For both trained models (\texttt{llava\_domain}, \texttt{llava\_vrag}) the MCC ordering is monotone, $\text{off} < \text{random} < \text{vrag}$, on all three benchmarks (e.g.\ CheXpert
\texttt{llava\_vrag}: $+0.275 < +0.387 < +0.472$). Because \textbf{random} supplies the
same amount of additional context as \textbf{vrag} but without relevance, the
consistent \textbf{vrag}$>$\textbf{random} gap shows that the improvement comes from the
clinical relevance of the retrieved cases, not from extra context alone. The base
\texttt{llava}, which was never trained for multi-image reasoning, benefits from
relevant retrieval but can be \emph{hurt} by irrelevant context (on MIMIC-CXR and IU
X-Ray its \textbf{random} MCC falls below \textbf{off}), underlining that exploiting
references is a learned capability supplied by VRAG finetuning (\texttt{llava\_vrag}).

\paragraph{V-RAG trades recall for a large drop in hallucination.} Relative to the mode \textbf{off}, the \textbf{vrag} configuration of \texttt{llava\_vrag} raises precision
sharply (e.g.\ CheXpert $0.805\!\rightarrow\!0.844$; MIMIC $0.736\!\rightarrow\!0.850$)
while recall decreases (e.g.\ CheXpert $0.541$; IU $0.350$): grounded in real
neighbours, the model becomes more conservative and answers \textit{``Yes''} only when the
evidence supports it. Since a false \textit{``Yes''} is the clinically dangerous error, this
precision-favouring shift is the desired behaviour for hallucination reduction, though
it comes at the cost of more missed findings.

\subsection{Retrieval-Quality Analysis}
The encoder comparison shows CheXzero recovers only $\approx\!8\%$ of
the report-similarity headroom to an oracle retriever, with the alternative encoder
lower still. Since retrieval quality upper-bounds how useful the references can be, this
identifies the retriever rather than the generator as the primary remaining
bottleneck and motivates stronger CXR retrieval encoders as future work.

\begin{table}[t]
\centering
\caption{CheXpert Plus \textit{test\_vqa} results (in-distribution, $n{=}6940$) set across three retrieval modes (\textit{off}, \textit{vrag}, \textit{random}).Best MCC per model in bold.} 
\label{tab:chexpert}
\small
\setlength{\tabcolsep}{2.5pt}
\begin{tabular}{|l|l|r|r|r|r|r|}
\hline
\textbf{Model} & \textbf{Mode} & \textbf{Acc} & \textbf{Prec} & \textbf{Rec} & \textbf{F1} & \textbf{MCC} \\
\hline
\multirow{3}{*}{\texttt{llava}}
 & off    & 0.571 & 0.549 & 0.792 & 0.649 & $+0.159$ \\
 & vrag   & 0.609 & 0.604 & 0.633 & 0.618 & $\mathbf{+0.218}$ \\
 & random & 0.592 & 0.611 & 0.507 & 0.554 & $+0.187$ \\
\hline
\multirow{3}{*}{\texttt{llava\_domain}}
 & off    & 0.530 & 0.516 & 0.946 & 0.668 & $+0.108$ \\
 & vrag   & 0.674 & 0.669 & 0.689 & 0.679 & $\mathbf{+0.349}$ \\
 & random & 0.631 & 0.646 & 0.579 & 0.611 & $+0.263$ \\
\hline
\multirow{3}{*}{\texttt{llava\_vrag}}
 & off    & 0.629 & 0.595 & 0.805 & 0.684 & $+0.275$ \\
 & vrag   & 0.720 & 0.844 & 0.541 & 0.659 & $\mathbf{+0.472}$ \\
 & random & 0.667 & 0.839 & 0.414 & 0.554 & $+0.387$ \\
\hline
\end{tabular}
\end{table}

\begin{table}[t]
\centering
\caption{MIMIC-CXR \textit{test\_vqa} results (external, $n{=}7056$).
set across three retrieval modes (\textit{off}, \textit{vrag}, \textit{random}). Best MCC per model in bold. }
\label{tab:mimic}
\small
\setlength{\tabcolsep}{2.5pt}
\begin{tabular}{|l|l|r|r|r|r|r|}
\hline

\textbf{Model} & \textbf{Mode} & \textbf{Acc} & \textbf{Prec} & \textbf{Rec} & \textbf{F1} & \textbf{MCC} \\
\hline
\hline
\multirow{3}{*}{\texttt{llava}}
 & off    & 0.607 & 0.575 & 0.822 & 0.677 & $+0.238$ \\
 & vrag   & 0.654 & 0.648 & 0.674 & 0.661 & $\mathbf{+0.308}$ \\
 & random & 0.588 & 0.618 & 0.460 & 0.528 & $+0.182$ \\
\hline
\multirow{3}{*}{\texttt{llava\_domain}}
 & off    & 0.559 & 0.535 & 0.912 & 0.674 & $+0.167$ \\
 & vrag   & 0.696 & 0.691 & 0.707 & 0.699 & $\mathbf{+0.392}$ \\
 & random & 0.638 & 0.666 & 0.555 & 0.605 & $+0.280$ \\
\hline
\multirow{3}{*}{\texttt{llava\_vrag}}
 & off    & 0.661 & 0.640 & 0.736 & 0.685 & $+0.325$ \\
 & vrag   & 0.710 & 0.850 & 0.509 & 0.637 & $\mathbf{+0.458}$ \\
 & random & 0.650 & 0.842 & 0.370 & 0.514 & $+0.363$ \\
\hline
\end{tabular}
\end{table}

\begin{table}[t]
\centering
\caption{IU X-Ray \textit{test\_vqa} results (external, $n{=}3076$).
set across three retrieval modes (\textit{off}, \textit{vrag}, \textit{random}). Best MCC per model in bold.}
\label{tab:iu}
\small
\setlength{\tabcolsep}{2.5pt}
\begin{tabular}{|l|l|r|r|r|r|r|}
\hline
\textbf{Model} & \textbf{Mode} & \textbf{Acc} & \textbf{Prec} & \textbf{Rec} & \textbf{F1} & \textbf{MCC} \\
\hline
\hline
\multirow{3}{*}{\texttt{llava}}
 & off    & 0.613 & 0.591 & 0.731 & 0.654 & $+0.232$ \\
 & vrag   & 0.626 & 0.670 & 0.498 & 0.571 & $\mathbf{+0.262}$ \\
 & random & 0.577 & 0.608 & 0.437 & 0.508 & $+0.161$ \\
\hline
\multirow{3}{*}{\texttt{llava\_domain}}
 & off    & 0.515 & 0.508 & 0.987 & 0.670 & $+0.089$ \\
 & vrag   & 0.639 & 0.661 & 0.573 & 0.614 & $\mathbf{+0.281}$ \\
 & random & 0.598 & 0.612 & 0.532 & 0.569 & $+0.197$ \\
\hline
\multirow{3}{*}{\texttt{llava\_vrag}}
 & off    & 0.572 & 0.546 & 0.860 & 0.668 & $+0.176$ \\
 & vrag   & 0.641 & 0.837 & 0.350 & 0.493 & $\mathbf{+0.346}$ \\
 & random & 0.604 & 0.777 & 0.291 & 0.423 & $+0.266$ \\
\hline
\end{tabular}
\end{table}

\begin{table}[!t]
\caption{Report-generation quality of \textit{llava\_domain} and
\textit{llava\_vrag}. $\Delta$ is the absolute gain; bold $p$-values
are significant at $p<0.05$, and $^{\dagger}$ marks $p<0.001$.}
\label{tab:report_gen}
\centering
\footnotesize
\setlength{\tabcolsep}{3pt}
\renewcommand{\arraystretch}{1.1}
\begin{tabular*}{\columnwidth}{@{\extracolsep{\fill}}lcccc@{}}
\hline
Metric & \textit{llava\_domain} & \textit{llava\_vrag} & $\Delta$ & $p$ \\
\hline
\hline
\multicolumn{5}{@{}l}{\textit{Lexical \& structural overlap}} \\
\quad ROUGE-L              & 0.1941 & 0.2716 & $+0.0775$ & $\mathbf{<0.0001}^{\dagger}$ \\[2pt]
\multicolumn{5}{@{}l}{\textit{Domain semantic alignment}} \\
\quad CXR-BERTScore (F1)   & 0.5170 & 0.5365 & $+0.0195$ & \textbf{0.0185} \\[2pt]
\multicolumn{5}{@{}l}{\textit{Clinical entities and relations}} \\
\quad RaTEScore            & 0.3992 & 0.4231 & $+0.0239$ & \textbf{0.0245} \\
\quad RadGraph-F1 (partial)& 0.0674 & 0.0733 & $+0.0058$ & 0.5513 \\[2pt]
\multicolumn{5}{@{}l}{\textit{Clinical finding labels (CheXbert F1)}} \\
\quad Micro, all 14        & 0.3323 & 0.3888 & $+0.0565$ & 0.0530 \\
\quad Macro, top 5         & 0.2960 & 0.3187 & $+0.0226$ & 0.5390 \\
\quad Macro, all 14        & 0.2295 & 0.2390 & $+0.0094$ & 0.7200 \\
\hline
\end{tabular*}
\end{table}

\subsection{Grpo Results and Retriever Collapse}
Across all five settings of $\lambda$, the retrieval rate decayed to zero: the policy converged on emitting \texttt{ANSWER NOW} for every question and never consulted the index. The control run is what makes this informative. At $\lambda{=}0.00$ retrieval carries no penalty whatsoever, so a policy that found retrieved evidence useful would face no pressure to abandon it. Collapse under $\lambda{=}0$ therefore cannot be attributed to the cost term, and instead indicates that retrieved references were, on balance,
degrading answer accuracy and the policy learned to avoid them because they were
misleading, not because they were expensive.

This is consistent with the encoder analysis of CheXzero. The neighbours are selected by global image similarity, which need not align with the presence or absence of the specific entity a question asks about. Two radiographs can be close in embedding space while disagreeing on cardiomegaly. Under the fixed mode evaluation, the model has no choice but to condition on such neighbours; given the option to decline, it declines. We regard this less as a failure of GRPO than as a second, independent measurement of the retrieval bottleneck, arrived at by a different route.

We note two confounds that a stronger version of this experiment should remove. First,
the malformed-response fallback in Eq.~\ref{eq:decision} makes non-retrieval the
default, which biases the early policy toward $z{=}0$ before any learning occurs.
Second, with $G{=}3$ and a four-valued reward, groups in which all rollouts agree
produce zero advantage and no gradient; the effective number of informative updates is
therefore well below $3{,}000$. Whether retrieval collapse survives a larger group
size, a symmetric parse fallback and an entity-aware retriever remains open.

\begin{figure}[t]
\centering
\includegraphics[width=0.89\linewidth, height=7.5cm]{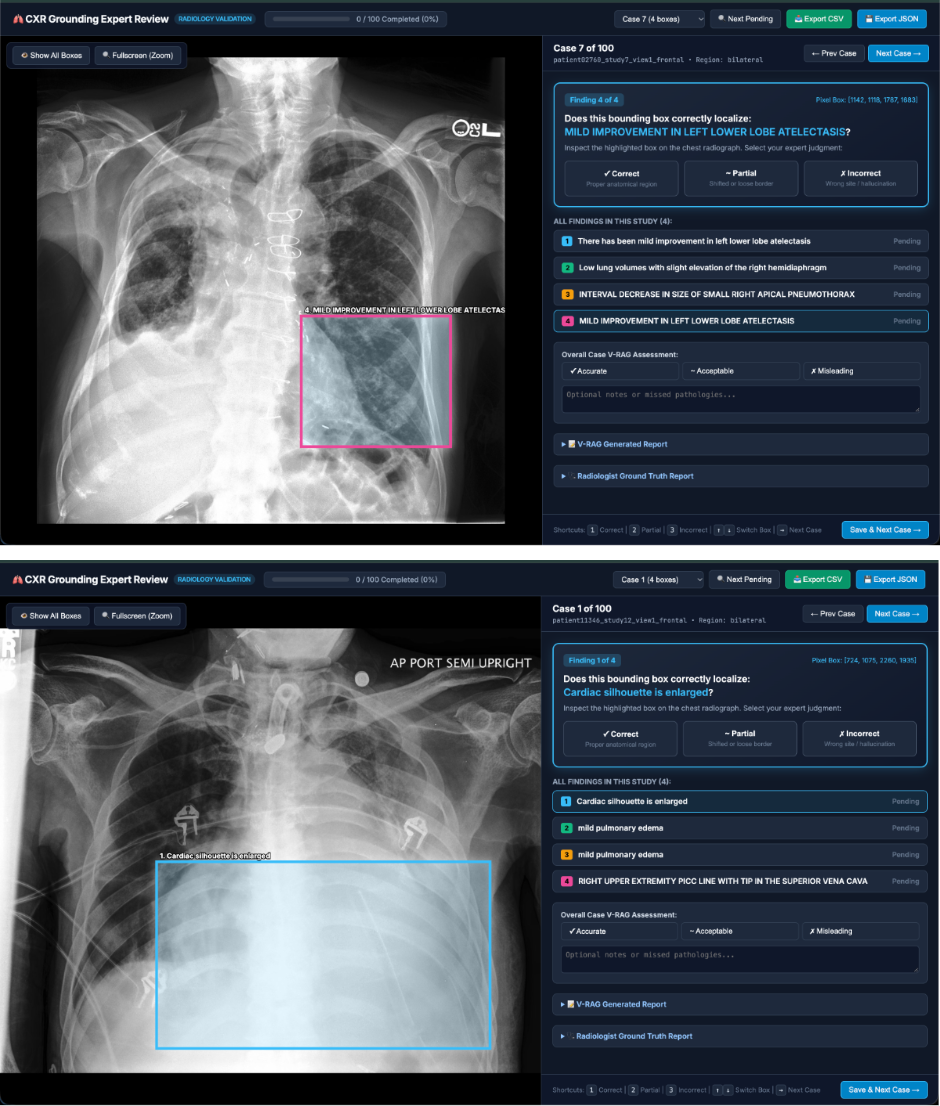}
\caption{MAIRA-2 localizes the corresponding findings in the retrieved report helping to verify whether the reported abnormalities are supported by the visual evidence in the input radiograph.}
\label{websiteapp}
\end{figure}

\subsection{Human Expert Evaluation}
The model decides to use external retrieval, a decision made by the GRPO. The hallucination rate reduces from 45.1\% to 15.6\% using our approach. To evaluate this further we developed an app and shared the generated reports with medical practitioners for review. We use MAIRA-2~\cite{bannur2024maira} for visually grounding of the image regions with reference to the generated report. The radiologists can choose the rating (accurate, acceptable and misleading) of the  report comparing with the areas of the bounding box marking formed by MAIRA-2, as shown in Fig.~\ref{websiteapp}. They are also given option to give suggestions to improve the framework.

\subsection{Limitations and Future Work} 
This work cannot be used as an alternative to radiologist, however the first version of this framework helps us in mitigating hallucinations to an extend and also helps in evidence based grounding. For report generation, retreival based on VRAG significantly improves ROUGE-L, CXR-BERTScore and RaTEScore over the domain-adapted baseline, whereas clinical level accuracy given by CheXbert and RadGraph does not improve significantly. In future we would like to extend this work by improving cross alignment for improved visual grounding and use of LLM as a judge as evaluator.  

\section{Conclusion}
 In this work, we introduce RadXAI, a framework that grounds a medical vision language model in retrieved chest X-rays and their reports, and also measures hallucination by a controlled probing that systematically compares no-retrieval, random-retrieval, and clinically relevant retrieval conditions. The framework uses Visual Retrieval Augmented Generation on CheXpert Plus dataset with a LLaVA 1.5-7B backbone and measures hallucination directly through \texttt{test\_vqa} balanced probing benchmark.  V-RAG fine tuning with retrieval is the strongest configuration on all three corpora,reaching MCC +0.472 on CheXpert Plus and cutting the hallucination rate from 45.1\% to 15.6\%. The monotone ordering off $<$ random $<$ vrag shows the relevance of retrieval relevance. These results add to the rapidly expanding field of hallucination mitigation in VLMs. The empirical findings in this work shows the retrieval relevance with visual grounding in hallucination reduction. Further reasoning chains is done using  RLVR and  grounding of the report using MAIRA-2 helps to localize the image regions for visual evidence. This limitation drives us to the future work to pursue re-ranking in the retriever and visual grounding of generated findings by multi modal cross alignment.

\section{Acknowledgements}
We gratefully acknowledge Dr. Anjala Shirin, Dr. Arshad, ESI Medical College, for their valuable support during this work. We sincerely appreciate their time and assistance in supporting our research for verifying the MAIRA-2 visual grounding with the generated report.

We have used Claude (Anthropic) for language editing and grammar correction of the manuscript. All AI-assisted content was reviewed and revised by the authors, who take full responsibility for the content of this article.

\bibliographystyle{IEEEtran}
\bibliography{ref}

\end{document}